\documentclass{article}
\usepackage{listings}
\lstdefinestyle{math}{
  basicstyle=\ttfamily,
  mathescape,
  columns=fullflexible,
  keepspaces=true,
}
\lstdefinestyle{R}{
  basicstyle=\ttfamily\bfseries\color{Blue4},
  columns=fullflexible,
  keepspaces=true,
  moredelim=**[is][\color{OrangeRed4}]{@}{@}
}
\usepackage{textcomp}
\usepackage[space=true]{accsupp}
\newcommand{\copyablespace}{\BeginAccSupp{method=hex,unicode,ActualText=00A0}\hphantom{x}\EndAccSupp{}}
\usepackage{minted} 
\usepackage{verbatim}
\usepackage{amsmath}
\usepackage{bbm}
\usepackage{amssymb}
\usepackage{amsthm}
\usepackage{mathrsfs}
\usepackage{mathtools}
\usepackage[margin=0.7in]{geometry}
\usepackage[x11names]{xcolor}
\usepackage{hyperref}
\hypersetup{
    colorlinks=true,
    linkcolor = Blue1,
    urlcolor = Blue1,
    citecolor=OrangeRed1,
    pdftitle = Gelfand Width of the ReLU Atomic Norm Ball,
    pdfauthor = Tom Winckelman
}
\usepackage[headsepline,footsepline,manualmark,markcase=noupper]{scrlayer-scrpage}
\usepackage{lastpage}
\usepackage{framed}
\usepackage{comment} 
\usepackage[toc,page]{appendix}
\usepackage{centernot}
\usepackage[T1]{fontenc}
\usepackage{fontawesome} 
\usepackage{lmodern} 
\usepackage{microtype} 
\usepackage{graphicx}
\usepackage{lipsum}
\usepackage{xparse} 
\usepackage{datetime}
\usepackage{tikz}
\usepackage{svg}
\usepackage{ulem}

\newcommand{\fhat}{\widehat{f}}

\newcommand{\cl}{\mathrm{cl}}

\newcommand{\conv}{\mathrm{conv}}
\newcommand{\op}{\mathrm{op}}

\newcommand{\dist}{\mathrm{dist}}

\newcommand{\sample}[2]{{#1}_1, \ldots, {#1}_{#2}}

\newcommand{\caln}{\mathcal{N}}

\newcommand{\cald}{\mathcal{D}}

\newcommand{\calx}{\mathcal{X}}

\newcommand{\ReLU}{\mathrm{ReLU}}

\newcommand{\likelihood}{\mathcal{L}}

\renewcommand{\nearrow}{\rotatebox[origin=c]{135}{$\downarrow$}}
\renewcommand{\searrow}{\rotatebox[origin=c]{45}{$\downarrow$}}

\newcommand{\dee}{\hspace{0.5mm}\mathrm{d}}

\NewDocumentCommand{\dint}{t\limits e{_^}}{%
  \mathop{
    \displaystyle\int
    \IfBooleanT{#1}{\limits}
    \IfValueT{#2}{_{#2}}
    \IfValueT{#3}{^{#3}}
  }%
}

\newcommand{\equalspace}{\hspace{1mm}=\hspace{1mm}}

\newcommand{\colonspace}{\hspace{1mm}\coloneqq\hspace{1mm}}

\newcommand{\leqspace}{\hspace{1mm}\leq\hspace{1mm}}

\newcommand{\southerncalifornian}[1]{\textsc{#1}}       
\newcommand{\plaintext}[1]{\text{#1}}

\newcommand{\mydefinition}[1]{\noindent\textbf{Definition: #1}}

\newcommand{\html}[2]{\href{#1}{\underline{\texttt{#2}}}}

\newenvironment{mydefine}[1]
    {
        \vspace{2mm}\begin{leftbar}\mydefinition{#1}\begin{quote}
    }{
        \end{quote}\end{leftbar}
    }
\newenvironment{mytheorem}
    {
    \vspace{2mm}\begin{theorem}\begin{leftbar}
    }{
    \end{leftbar}\end{theorem}
    }

\newenvironment{mylemma}
    {
    \vspace{2mm}\begin{lemma}\begin{leftbar}
    }{
    \end{leftbar}\end{lemma}
    }
\newenvironment{mycorollary}
    {
    \vspace{2mm}\begin{corollary}\begin{leftbar}
    }{
    \end{leftbar}\end{corollary}
    }
\clearpairofpagestyles
\automark*{section}
\automark*{subsection}
\automark*{subsubsection}
\newtheoremstyle{plainsl}
  {8pt plus 2pt minus 4pt}
  {8pt plus 2pt minus 4pt}
  {\slshape}
  {0pt}
  {\bfseries}
  {.}
  {5pt plus 1pt minus 1pt}
  {}

\theoremstyle{plainsl}
  \newtheorem{theorem}{Theorem}[section]
  \newtheorem{proposition}[theorem]{Proposition}
  \newtheorem{lemma}[theorem]{Lemma}
  \newtheorem{corollary}[theorem]{Corollary}
  \newtheorem{conjecture}[theorem]{Conjecture}
\theoremstyle{definition}

 \theoremstyle{remark}

\newcommand{\RR}{\mathbb{R}} 
\newcommand{\NN}{\mathbb{N}} 

\renewcommand{\SS}{\mathbb{S}}

\newcommand{\eps}{\varepsilon}
\newcommand{\tup}[1]{\left( #1 \right)} 
\newcommand{\set}[1]{\left\{ #1 \right\}}

\excludecomment{verlong}
\includecomment{vershort}
\excludecomment{noncompile}
\excludecomment{teachingnote}
\newcommand{\doctitle}{Gelfand Width of the ReLU Atomic Norm Ball}

\newcommand{\duedate}{Fall 2026}
\newcommand{\organization}{Written by: Tom Winckelman}
\ihead{\doctitle} 
\ohead{\duedate} 
\ifoot{\organization} 
\ofoot{Page \thepage\ of \pageref*{LastPage}} 
\begin{document}

{
    \huge
    \noindent
    \noindent
    \textbf{\doctitle}
    
    \vspace{3mm}
    
    \large
    \noindent
    \noindent
    \southerncalifornian{Written by Tom Winckelman}
    
    \normalsize
}

\vspace{5.5mm}
\noindent\hrulefill

{
    \renewcommand{\baselinestretch}{0.01}\normalsize
    \tableofcontents
}
\vspace{4mm}
\noindent\hrulefill

\vspace{2mm}
\begin{leftbar}
\begin{quote}
    \textbf{Abstract:}
    We show that the Gelfand width from the title satisfies
$
    d^m
\lesssim_d
    m^{-\tup{\frac 12 + \frac{3}{2d}}}
$.
    The previous upper bound was
$
    d^m \lesssim_d \min\!\big\{
        m^{ -\tup{\frac 14 + \frac{3}{8d+12}} } \mathrm{polylog}_d(m)
    ,\,
        m^{-\frac{3}{2d}}
    \big\}\!
$
    and the lower bound was
$
    d^m
\gtrsim_d
    m^{-\tup{\frac 12 + \frac{3}{2d}}}
$.
    Thus, the upper bound proven in this note is optimal, answering a significant open question in the approximation theory of neural networks.
\end{quote}
\end{leftbar}
\vspace{-3mm}

\section{Setup}

Let us first define the terminology appearing in the title and abstract of this note.

\begin{mydefine}{Atomic Norm}
    Let $H$ be a Hilbert space.
    Given any $\cald \subset H$ (which we shall call ``the dictionary''),
    we define \textbf{the atomic norm of $\cald$} to be the gauge function
$
    \|f\|_\ast \coloneqq \inf\{ t \in(0,\infty) : f \in tB_\ast \}
$
    of the set $B_\ast \coloneqq \cl(\conv(\cald \cup -\cald))$.
\end{mydefine}

The term ``dictionary'' comes from the perspective of dictionary learning, but the term ``atoms'' is also widely recognized (see, e.g., \cite{atoms}).
Similar constructions are at the heart of under-determined linear algebra such as compressive sensing (see, e.g., section 2.2 of \cite{atoms} for a detailed list of 12 different examples)
and special cases have been considered since much earlier
(e.g., the $\ell^1$ norm of the Fourier coefficients of a periodic function, which is called the Wiener algebra norm and often denoted $\| \cdot \|_{A(\mathbb T)}$).
Contemporarily, the most canonical examples are the following.
\begin{itemize}
    
    \item
    (\textit{compressive sensing})
    The relevant Hilbert space is $H = \ell^2(\RR^N)$.
    The relevant dictionary is the standard basis.
    The resulting atomic norm is the $\ell^1(\RR^N)$ norm.

    \item
    (\textit{low rank matrix recovery})
    A relevant Hilbert space is $H = \RR^{n \times n}$ with the Frobenius norm.
    The relevant dictionary is the set of Frobenius-normalized rank 1 matrices.
    The resulting atomic norm is the nuclear norm.

\end{itemize}
Regarding the latter example, note that the normalization of the dictionary matters, as scaling $\cald$ by a constant inflates $B_\ast$ by the same factor.
The dictionary always needs to be constrained somehow as,
if $\cald$ is unbounded, then so is $B_\ast$.
In this paper, we are concerned with the following specific case.

\begin{mydefine}{ReLU Dictionary and ReLU Atomic Norm}
    We define \textbf{the ReLU dictionary} to be the set of functions
    $\cald = \{ x \mapsto \ReLU( a^\intercal x + b) : a\in\SS^{d-1}, |b| \leq 1 \}$
    where $\ReLU(x) \coloneqq \max\{x,0\}$.
    We define \textbf{the ReLU atomic norm} to be the atomic norm of the ReLU dictionary as a subset of $H_d \coloneqq L^2(\calx,\mu)$
    where $\calx$ is the unit ball in $\ell^2(\RR^d)$ and $\mu$ is its uniform measure.
\end{mydefine}

In this context, the atomic norm is widely studied and often called the ``variation norm'' (see, e.g., \cite{Bach,Stephan,intro}).
The term ``variation'' dates back to at least \cite{Barron}.
In honor thereof, $\|\cdot\|_\ast$ has also been called the ``Barron norm'' (see, e.g.,~\cite{Stephan}, which also gives an analogous construction for deep networks).
Still, at least one other name for it is the ``path-norm'' (see, e.g.,~\cite{path norm}).
There are various equivalent definitions of it (see, e.g., \cite{Bach,Stephan}),
as well as some non-equivalent but closely related norms
(such as the norm called ``$\|\cdot\|_{\likelihood_1}$'' in \cite{DeVore}
and the spectral norm called ``$C_{f,B}$'' in \cite{Barron}).

Letting $\|\cdot\|_\ast$ denote the atomic norm of the ReLU dictionary,
the set of functions $f$ with $\|f\|_\ast<\infty$ is generally believed to be the most natural Banach space for the mathematical analysis of shallow ReLU networks.
For deep networks, various constructions have been proposed and a consensus has not yet emerged (see, e.g., Table 1 in \cite{star-shaped}).

Going back to the mention of normalization above, it would be interesting in future work to consider normalizations other than $a \in \mathbb{S}^{d-1}$ and domains $\calx$ other than the $\ell^2(\RR^d)$ unit ball.
The method presented below generalizes readily.

\section{Motivation}

In the past few years, there has been a recent wave of improvements in estimating various ``statistics'' of the ReLU atomic norm space.
However, a very important one which remains undetermined is the Gelfand width of the norm ball.

\begin{mydefine}{Gelfand Widths of a Set}
    Given a subset $A$ of a normed space $(Y,\|\cdot\|_Y)$, define
\begin{align}
    d^m \hspace{-0.3mm} (A,Y)
\;\colonspace
    \inf_{\substack{
        L : Y\to\RR^m \\
        \plaintext{bounded} \\
        \plaintext{linear}
    }}
    \,\sup_{f \in \ker(L) \cap A} \|f\|_Y.
    \label{def width}
\end{align}
\end{mydefine}

As the name would suggest, the Gelfand \textit{width} admits a purely geometric interpretation,
but in this work we are instead inspired by associations with compressive sensing and low rank matrix recovery.
Let us briefly explain those.

Under the umbrella of dictionary learning,
there is an intuitive analogy between the sparsity of a vector, the rank of a matrix, and the width of a shallow neural network---each is the number of terms in a dictionary expansion.
However, while it is straightforward to define concepts from compressive sensing for the ReLU dictionary, mathematical proofs are few and far between.
A long-term goal for the mathematical study of neural networks is to provide error bounds on the
algorithms analogous to LASSO which can be used for neural network training
(see, e.g., see Corollary 15 in \cite{path norm}).
The Gelfand width is an important benchmark, as it is essentially smallest possible error bound.

To see this informally, suppose that incomplete information about a function $f_o \in B_\ast$ is obtained in the form of the values $y_o \coloneqq Lf_o$ where $L : H \to \RR^m$ is a rank $m$ bounded operator.
Any 
$
    \fhat
\in
    \arg\min_{f \in B_\ast} \|y_o-Lf\|_{\RR^m}
$---i.e., any empirical risk minimizer for the class $B_\ast$---must satisfy $L\fhat = y_o$ to solve this minimization problem.
In that case, $\fhat-f_o \in \ker(L) \cap 2B_\ast$.
So, the error $\|\fhat-f_o\|_H$ of the fitted model could in principle be as large as $2\sup_{f \in \ker(L) \cap B_\ast} \|f\|_H$.
This suggests that, even in the most favorable setting of a correctly specified model class with optimal, noiseless data, an error rate $\lnsim d^m(B_\ast,H)$ cannot be promised.
Theorem 10.? in \cite{Holger_Simon} makes this more precise and also treats algorithms other than empirical risk minimization.

Based on this interpretation, computing the Gelfand width has potential implications for the typical regression problem in machine learning.
For instance, although it is not emphasized, our proof of Theorem \ref{General Result on the Gelfand Width}
reveals Gaussian linear measurements that achieve the rate-optimal Gelfand width,
which is a nice analogy with compressive sensing and low rank matrix recovery.

\section{Main Results and Relation to the Literature}

Let $B_\ReLU$ denote the ball of the ReLU atomic norm.
Recall that this is defined as a closure in a Hilbert space $H_d$.
Prior to this note, it was already well known that tools from statistical learning theory yield
the upper bound
\begin{align*}
    d^m \hspace{-0.3mm} ( B_\ReLU, H_d \big)
\;\lesssim\;
    \frac{1}{m^{1/4}}.
\end{align*}
This was improved very recently in \cite{Rahul}, whose work implies
\footnote{
It is technical to obtain a bounded linear functional on $L^2(\calx,\mu)$ from their work---as needed for the definition of Gelfand width---but it can be done.
One could fix the sampling sites given by Proposition 5 in \cite{Rahul},
replace each point evaluation by the integral average over a tiny ball centered around each site,
and carry out a limiting argument using equicontinuity of the ReLU dictionary.
Although point evaluations are interesting in their own right,
we do not emphasize these details since we develop a stronger estimate on the Gelfand width.
}
that
\begin{align}
    d^m \hspace{-0.3mm} ( B_\ReLU, H_d \big)
\;\leq\;
    \frac{\mathrm{polylog}_d(m)
    }{m^{1/4 \,+\, 3/(8d+12)}} \label{old upper bound}
\end{align}
with unspecified logarithmic terms.
By going through the Kolmogorov widths, Theorem 5 in \cite{Jonathan} implies
\begin{align}
    d^m(B_{\mathrm{ReLU}},H_d)
\;\leq\;
    \frac{A_d}{m^{3/(2d)}}
    \label{other old upper bound}
\end{align}
where $A_d$ is a constant depending on $d$.
For $d \leq 4$, \eqref{other old upper bound} is stronger than \eqref{old upper bound}.
However, neither matches the lower bound.
Specifically, by going through the Bernstein widths, Theorem 9 in \cite{Jonathan} implies
\footnote{
A difference in convention makes their dictionary a superset of ours.
Hence, transferring the lower bound requires the observation that this difference in convention only affects the constant.
Indeed, if biases are taken to lie in the interval $[-2,2]$ in \cite{Jonathan}---rather than $[-1,1]$ as in this note---then either of the resulting atomic norms is at most two times the other.
}
\begin{align}
    d^m \hspace{-0.3mm} ( B_\ReLU, H_d \big)
\;\geq\;
    \frac{c_d}{m^{1/2 \,+\, 3/(2d)}}
    \label{lower bound}
\end{align}
for $d > 1$, where $c_d$ is a constant depending on $d$.
\footnote{
Meanwhile, \eqref{lower bound} can be confirmed for $d=1$ as follows.
If $h_1, \ldots, h_n$ are disjointly supported height $1$ hat functions on an evenly spaced mesh then
$
    \|\sum_j c_j h_j\|_\ast
\lesssim
    n\|c\|_{\ell^1(\RR^n)}
\leq
    n^{3/2}\|c\|_{\ell^2(\RR^n)}
\asymp
    n^2 \|\sum_j c_jh_j \|_{L^2(\calx,\mu)}
$.
Calling $E \coloneqq \mathrm{span}\{h_1,\ldots,h_n\}$,
there is consequently an $L^2(\calx,\mu)$ ball $B$ of radius $\asymp n^{-2}$ with
$
    B \cap E \subset B_\ReLU
$.
Putting $n = m+1$, for each non-zero rank $m$ linear operator $L$ there is a non-zero $h \in \ker(L) \cap E$,
which can be rescaled to $\Tilde{h} \in \ker(L) \cap E \cap B_\ReLU$ with $\|\Tilde{h}\|_{L^2(\calx,\mu)} \asymp n^{-2}$
leading to
$
    d^m(B_\ReLU,H_1)
\gtrsim
    n^{-2}
\asymp
    m^{-2}
$.
}
The discrepancy between \eqref{old upper bound} and \eqref{lower bound} is wide, and further bounds on $d^m$ are posed as an open challenge in \cite{Jonathan} (see printed page 511).
In this note we prove
\begin{align}
    d^m \hspace{-0.3mm} ( B_\ReLU, H_d \big)
\;\leq\;
    \frac{C_d}{m^{1/2 \,+\, 3/(2d)}}
    \label{new upper bound}
\end{align}
where $C_d$ is another constant depending on $d$.

In addition to the result itself,
the method of proof is also interesting.
To obtain \eqref{new upper bound}, we show that one of the standard tools for estimating Gelfand \textit{numbers}---Theorem 1.5' in \cite{Gordon}, discussed in more detail below---applies just as easily to the Gelfand \textit{widths}.
To see why this is an improvement, first recall the definition of the Gelfand \textit{numbers}.

\begin{mydefine}{Gelfand Numbers of a Linear Operator}
    Given a linear operator $T : X \to Y$ between normed spaces, define
\begin{align}
    c_m(T)
\;\colonspace
    \inf_{\substack{
        L : X\to\RR^m \\
        \plaintext{bounded} \\
        \plaintext{linear}
    }}
        \,\sup_{\substack{
            x \in \ker(L) \cap B_X
        }} \|Tx\|_Y
        \label{def number}
\end{align}
    where $\|\cdot\|_Y$ is the norm of $Y$ and $B_X$ is the unit ball of $X$ (in this note a ``ball'' is \textit{always} closed).
\end{mydefine}

\vspace{2mm}
The historical literature has mostly focused on Gelfand \textit{numbers} rather than \textit{widths}.
Due to this limitation, for the ReLU dictionary $\cald$,
the authors in \cite{Jonathan} are able to obtain upper bounds on the Gelfand \textit{numbers} of the so-called ``synthesis operator''
$
    T_\cald : \ell^1(\cald) \to H
$
defined $T_\cald c \coloneqq \sum_{\varphi\in\cald} c_\varphi \hspace{0.3mm} \varphi$
but are not able to obtain upper bounds on the Gelfand \textit{widths} of the ReLU atomic norm ball.
The same source emphasizes this distinction, calling attention to the fact that
\begin{align*}
    c_m(T_\cald)
\;\leq\;
    d^m(B_\ast,H).
\end{align*}
See also Proposition 1 in \cite{Jonathan} for a finite-dimensional example in which the difference is strict.

The best tool for bounding the Gelfand \textit{numbers} is often Theorem 1.5' in \cite{Gordon}.
We digress to present this because it also introduces the machinery necessary for our own upper bound.
That machinery includes the Gaussian width, which we must define for an infinite-dimensional setting.

\begin{mydefine}{Gaussian Width}
    Let $X$ be a normed vector space.
    For any $A \subset X$, define
\begin{align*}
    w^X\!(A)
\;\coloneqq\;
    \sup_{k=1}^\infty \sup_{\substack{
        P : X\to\ell^2(\RR^k) \\
        \|P\|_\op \,\leq\, 1
    }}
    w(PA)
\end{align*}
    where, to be clear, the inner supremum is taken over all weakly contractive linear functions $X \to \ell^2(\RR^k)$.
\end{mydefine}

There are various equivalent definitions of the Gaussian width that we could have used instead.
This one just happened to be slightly more efficient for our purposes.
We will use without proof certain properties that one would naturally expect from the Gaussian width, which are readily verified.
For instance,
$
    A \subset B
\implies
    w^H\!(A) \leq w^H\!(B)
$.

Recall that, for $A \subset \RR^N$, we generally have
$
    d^m(A,\ell^2(\RR^N))
\lesssim
    w(A)/\sqrt{m}
$
(see, e.g., Theorem 1.5 in \cite{Gordon} for the convex case).
Because this upper bound is not sharp when $A$ is the $\ell^1(\RR^N)$ unit ball, the following quantity was introduced instead.

\begin{mydefine}{Gordon Width}
    Let $H$ be a separable Hilbert space with unit ball $B_H$.
    For any $A \subset H$ and any integer $m>0$, define
\begin{align*}
    r_m^H \hspace{-0,3mm} (A)
\;\coloneqq\;
    \inf\!\set{
        r \in (0,\infty)
    \;:\;
        w^H\!\big( A \cap rB_H\big)
    <
        a_m \hspace{0.3mm} r
    }\!
\end{align*}
    where $a_m$ denotes the expected $\ell^2(\RR^m)$ norm of a $\caln(0,I_{m \times m})$ vector,
    which satisfies
$
    \frac{m}{\sqrt{m+1}} < a_m < \sqrt{m}.
$
\end{mydefine}

The terminology ``Gordon width'' is not standard.
In \cite{Shahar} it is said that this quantity first appeared implicitly in~\cite{Milman}.
It has been used many times in the study of Gaussian widths although it is not entirely well known, in the sense that many authors who have studied Gelfand widths are not familiar with it.
To the author's knowledge, $r_m$ has never been given a proper name,
although it has sometimes been referred to as a ``fixed point quantity'' or ``critical level.''
The term ``Gordon width'' is adopted only because the author personally associates this quantity with the influential paper \cite{Gordon}.

Whatever it is called, $r_m^H\hspace{-0.3mm}(A)$ is intended to be sharper than the rate $w^H\!(A)/\sqrt{m}$ which appears often in high-dimensional probability.
Indeed, the particular choice
$
    r
\coloneqq
    w^H\!(A) \sqrt{2/m}
>
    w^H\!(A) / a_m
$
trivially satisfies
$
    w^H\!( A \cap rB_H )
\leq
    w^H\!(A)
<
    a_m \hspace{0.1mm} r
$,
so that
\begin{align}
    r_m^H\hspace{-0.3mm}(A)
\;\leq\;
    \sqrt{2} \, \frac{w^H\!(A)}{\sqrt{m}}.
    \label{Gordon improves Gaussian}
\end{align}
Theorem 1.5 in \cite{Gordon} gives sufficient conditions for the Gordon width to upper bound the Gelfand width, stating that
\begin{align}
    d^m\hspace{-0.2mm}(K,H)
\;\leq\;
    \hspace{0.3mm} r_m^H\hspace{-0.3mm}(K)
    \label{all the widths}
\end{align}
whenever $H$ is finite-dimensional and $K$ is a closed convex body containing a neighborhood of zero.
Importantly, there are cases when $r_m^H\hspace{-0.3mm}(A)$ can be asymptotically smaller than $w^H\!(A)/\sqrt{m}$.
The classic motivation for the Gordon width is that, when $H = \ell^2(\RR^N)$ and $A$ is the $\ell^1(\RR^N)$ ball,
we have
$
    r_m^H\hspace{-0.3mm}(A) \sim \sqrt{\ln(eN/m)/m}
\ll
    \sqrt{\ln(N)/m} \sim w^H\!(A)/\sqrt{m}
$;
so, $r_m^H\hspace{-0.3mm}(A)$ gives the optimal upper bound in this case.
We find that the same story unfolds with $A = B_\ReLU$.

The first point of this note is to observe that, more generally,
\eqref{all the widths} holds whenever $H$ is a separable Hilbert space and $K$ is bounded and star-shaped (see Theorem \ref{General Result on the Gelfand Width}).
The second point is to present a method for estimating $r_m^H\hspace{-0.3mm}(K)$ (see Corollary~\ref{Converse to Carl's Inequality}).
Finally, after preparing these tools, we use them to deduce the optimal upper bound on $d^m(B_\ReLU,H_d)$ as a one-line consequence of the work in~\cite{Jonathan}.

After already developing the main arguments of this note, AI tools were used to uncover alternative proofs for Theorem \ref{General Result on the Gelfand Width} and Corollary \ref{Converse to Carl's Inequality} under slightly less generality.
For the former, it is possible to extend Theorem 1.5' in \cite{Gordon} using a limiting argument to show that,
for any bounded operator $T : X \to H$ from a Banach space into a separable Hilbert space,
\begin{align}
    c_m(T) \;\leq\; r_m^H \hspace{-0.3mm} \big( T(B_X) \big).
    \label{Gordon's bound on the Gelfand numbers}
\end{align}
Then, under a compactness assumption which is satisfied by the ReLU atomic norm ball, one has
$
    c_m(I : X \to H) = d^m(B_X,H)
$.
With this, \eqref{Gordon's bound on the Gelfand numbers} turns into the same conclusion as our Theorem \ref{General Result on the Gelfand Width}---although only when $K$ is convex, which is admittedly sufficient for estimating $d^m(B_\ReLU,H_d)$.
For the latter, using the same compactness assumption,
one can pass from Gelfand \textit{numbers} to Gelfand \textit{widths} in equation~(19) of \cite{alternative},
resulting in a slightly weaker conclusion than our Corollary~\ref{Converse to Carl's Inequality}---bounding $d^m(K,H)$ instead of bounding the larger quantity $r_m^H\hspace{-0.3mm}(K)$.
Again, the alternative proof only holds for convex $K$ but is sufficient for estimating $d^m(B_\ReLU,H_d)$.

The author was not able to locate a reference with infinite-dimensional $H$ and star-shaped $K$.
Theorem 2.3 in \cite{Shahar} addresses the case when $K$ is star-shaped and $H$ is finite-dimensional.
Theorem 1.4 in the same source provides an infinite-dimensional result.
However, that one does not apply directly to our case of interest, since it uses Talagrand's $\gamma_2$ functional with respect to the $\psi_2$ norm,
resulting in an upper bound potentially much larger than ours which uses the Gaussian width
(which is, essentially, the $\gamma_2$ functional with respect to the $L^2(\calx,\mu)$ norm).
Moreover, for star-shaped $K$, $d^m(\conv(K),H)$ and $d^m(K,H)$ are generally different.
For example, if $H = \ell^2(\RR^n)$ and $K$ is the set of 1-sparse vectors with Euclidean norm at most $1$, then $d^m(K,H) = 0 < d^m(\conv(K),H)$ for $m<n$.

We wish to disseminate the argument below for star-shaped $K$ 
because \cite{star-shaped} introduces a specific star-shaped set relevant to deep ReLU networks whose Gelfand widths we would like to compute in future work.
Moreover, even in cases where alternative proofs are available,
they were not known, as evidenced by the fact that the optimal upper bound on $d^m(B_\ReLU,H_d)$ had yet to be determined prior to this note.
In the next section, we develop these proofs before applying them to estimate $d^m(B_\ReLU,H_d)$ in the following section.

\section{General Results on Gelfand Widths}

As discussed above, the following results were already known in some cases.
In this section, let $H$ be any separable Hilbert space.
We begin by verifying what is essentially just a WLOG assumption.

\begin{mylemma}
\label{WLOG Assumption}
\textbf{For Bounded, Star-Shaped $K$, $r_m^H\hspace{-0.3mm}(K)< \infty \implies \lim_m d_m(K,H) = 0$}
\\
Suppose that $K \subset H$ is bounded, satisfies the ``star-shaped'' property $tK \subset K$ for all $t \in [0,1]$ and, also, $r_m^H\hspace{-0.3mm}(K) < \infty$.
Then, for every $\eps>0$, there is a finite-dimensional subspace $V \subset H$ with $\sup_{f \in K} \dist_H(f,V) \leq \eps$.
\end{mylemma}

\begin{proof}
\ref{WLOG Assumption}
\quad
We prove the contrapositive.
Namely, suppose that, for some $\eps_o>0$,
every finite-dimensional subspace $V \subset H$ satisfies $\sup_{f \in K} \dist_H(f,V) > \eps_o$.
We will prove that $r_m^H \hspace{-0.3mm} (K) = \infty$.
As an initial observation, since the span $W$ of an $\eps_o$-net for $K$ would satisfy $\sup_{f \in K} \dist_H(f,W) \leq \eps_o$,
we have that $K$ cannot be covered by finitely many balls with radius $\eps_o$.
Let us show that this implies $w^H\!(K)=\infty$ by Sudakov minoration.

Fix an arbitrary $N\in\NN$.
By the standard comparison between covering numbers and packing numbers,
it follows that we can produce $\sample{f}{N} \in K$ satisfying $\|f_i - f_j\|_H > \eps_o$ for all $i \neq j$.
\footnote{
Recursively, choose $f_{n+1} \in K \setminus ( B(f_1,\eps_o) \cup\cdots\cup B(f_n,\eps_o) )$.
}
Call $V_N \coloneqq \mathrm{Span}\{ \sample{f}{N} \}$.
Let $P_N : H \to V_N$ be the projection operator and let $\iota_N : V_N\to\ell^2(\RR^N)$ be a linear isometry.
Call $y_j \coloneqq \iota_N(f_j)$.
Then,
$
    w^H\!(K)
\geq
    w(\iota_N P_N(K))
$
by definition of $w^H\!(\,\cdot\,)$ and
$
    w(\iota_N P_N(K))
\geq
    w(\{ \sample{y}{N}\} )
$
because $\sample{f}{N} \in K$.
Sudakov minoration is essentially equivalent to the fact that, since $\{y_i\}$ are $\eps_o$-separated,
$
    w(\{ \sample{y}{N}\} )
\gtrsim
    \eps_o\sqrt{\ln(N)}
$.
Specifically, the latter can be obtained by applying Theorem 8.1.13 in \cite{Vershynin} to $\eps = \eps_o/3$
(in fact, the proof thereof essentially reduces to this case).
Since $N$ was arbitrary,
we get $w^H\!(K) \gtrsim \eps_o\sqrt{\ln(N)} \nearrow \infty$ as $N\to\infty$, i.e., $w^H\!(K) = \infty$.

Finally, let us show that this in turn implies $r_m^H\!(K) = \infty$ under our additional assumptions on $K$.
Since $K$ is bounded, write
$
    K \subset RB_H
$.
Using this and the star-shaped assumption, for all $r>0$ we have
$
    \min\{ 1, r/R \} K \subset K \cap rB_H
$
and, thus,
$
    w^H\!(K \cap rB_H)
\geq
    \min\{ 1, r/R \} \, w^H\!(K)
=
    \infty
$.
Hence, $r_m^H\hspace{-0.3mm}(K) = \infty$ by the convention that $\inf(\varnothing) = \infty$.
\end{proof}

\begin{mytheorem}
\label{General Result on the Gelfand Width}
\textbf{General Result on the Gelfand Width}
\\
If $K \subset H$ is bounded and satisfies the ``star-shaped'' property that $tK \subset K$ for all $t \in [0,1]$, then
\begin{align*}
    d^m(K,H)
\;\leq\;
    r_m^H\hspace{-0.3mm}(K).
\end{align*}

\end{mytheorem}

\begin{proof}
\ref{General Result on the Gelfand Width}
\quad
Assume without loss of generality that $r_m^H\hspace{-0.3mm}(K) < \infty$.
Fix $r>0$ satisfying
\begin{align}
    w^H\!\big(K \cap rB_H\big)
\;<\;
    a_m \hspace{0.3mm} r
    \label{r inequality}
\end{align}
as well as $\eps>0$ on which restrictions will be derived.
By Lemma \ref{WLOG Assumption}, take a finite-dimensional subspace $V \subset H$ whose projection $P_V : H \to V$ satisfies
$
    \sup_{f \in K} \|(I-P_V)f\|_H
\leq
    \eps
$.
Let $\iota_V : V \to \ell^2(\RR^N)$ be any linear isometry.
For $f \in K$, we have
$
    \|f\|_H
\leq
    \|P_Vf\|_H + \eps
$
and, so, it remains to estimate $\|P_Vf\|_H$.

The following result from random matrix theory has been widely applied to estimate the Gelfand width of subsets of~$\ell^2(\RR^N)$.
If $C \subset r \hspace{0.3mm}  \SS^{N-1}$ satisfies $w(C) < a_m \hspace{0.3mm} r$,
there exists a realization $A \in \RR^{m \times N}$ of a Gaussian random matrix satisfies $\inf_{x \in C} \|Ax\|_{\RR^m} > 0$
(see, e.g., Theorem 1.4 of \cite{Gordon}).
Since $\iota_VP_V$ contracts and $S_H \subset B_H$, \eqref{r inequality} implies that
$
    w(\iota_VP_V(K \cap rS_H))
<
    a_m \hspace{0.3mm} r
$.
So, one might wish to apply the stated result to $C = \iota_VP_V(K \cap rS_H)$.
However, this is not a subset of $r \hspace{0.3mm} \SS^{N-1}$.
An elegant approach would be to apply the less well known Theorem 9.1.1 in \cite{Vershynin}, which removes the hypothesis that $C$ is contained in a sphere.
However, to get an explicit constant (of $1$), we do the following instead.

Intuitively, since
$
    \big| \|f\|_H - \|P_Vf\|_H \big|
\leq
    \eps
$
for all $f \in K$, we may be able to replace $S_H$ with $S_V \coloneqq \{ f\in H : \|P_Vf\|_H=1\}$,
which $\iota_VP_V$ maps into $\SS^{N-1}$.
To this end, we claim that
\begin{align}
    K \cap rS_V
\;\subset\;
    \frac{r+\eps}{r} \big( K \cap rB_H \big).
    \label{claim}
\end{align}
On one hand, the star-shaped assumption gives
$
    K \cap rS_V
\subset
    K
\subset
    \frac{r+\eps}{r} K
$.
On the other hand, each $f \in K \cap rS_V$ satisfies
$
    \|f\|_H
\leq
    \|P_Vf\|_H + \eps
=
    r+\eps
$,
so that
$
    K \cap rS_V
\subset
    (r+\eps) B_H
=
    \frac{r+\eps}{r} rB_H
$.
By these combined, \eqref{claim} is true.

For small enough $\eps>0$, \eqref{r inequality} implies
$
    \frac{r+\eps}{r} \hspace{0.3mm} w^H\!(K \cap rB_H)
<
    a_m \hspace{0.3mm} r
$.
For $\eps$ that small, by \eqref{claim} and contractivity of $\iota_VP_V$,
\begin{align*}
    C
\;\coloneqq\;
    \iota_VP_V \big( K \cap rS_V \big)
\hspace{1cm}
\text{satisfies}
\hspace{1cm}
    w(C)
\;\leq\;
   \frac{r+\eps}{r} w\big( \iota_VP_V( K \cap rB_H) \big)
\;\leq\;
    \frac{r+\eps}{r} w^H\!\big( K \cap rB_H \big)
\;<\;
    a_m \hspace{0.3mm} r.
\end{align*}
Since this choice of $C$ is a subset of $r \hspace{0.3mm} \SS^{N-1}$, by the result mentioned earlier there exists a matrix $A \in \RR^{m \times N}$ satisfying
$
    \inf_{x \in C} \|Ax\|_{\RR^m} > 0
$.
Since this choice of $C$ depends on both $r$ and $\eps$,
we conclude that, for some $\alpha_{r,\eps}>0$, there is a bounded linear operator $L_{r,\eps} : H\to\RR^m$
(namely, $L_{r,\eps} \coloneqq A \iota_VP_V$)
satisfying
$
    \|L_{r,\eps}(f)\|_{\RR^m}
\geq
    \alpha_{r,\eps}
$
for all $f \in K \cap rS_V$.
Next, using a somewhat well known trick, we show that for star-shaped $K$ this yields a bound for all $f \in K$.

If $f \in K$ and $\|P_Vf\|_H \geq r$, then
$
    g \coloneqq (r/\|P_Vf\|_H) f
$
satisfies $g \in rS_V$ and, by the star-shaped assumption, $g \in (r/\|P_Vf\|_H) K \subset K$.
In that case, $\|L_{r,\eps}(g)\|_{\RR^m} \geq \alpha_{r,\eps}$ and, so,
$
    \|P_Vf\|_H
\leq
    \frac{r}{\alpha_{r,\eps}} \|L_{r,\eps}(f)\|_{\RR^m}
$.
Alternatively, if $f \in K$ and $\|P_Vf\|_H < r$, this itself upper bounds $\|P_Vf\|_H$.
For arbitrary $f \in K$, by taking whichever bound applies, we get
\begin{align*}
    \|P_Vf\|_H
\;\leq\;
    \max\!\set{
        \frac{r}{\alpha_{r,\eps}} \|L_{r,\eps}(f)\|_{\RR^m}
    ,\,
        r
    }\!.
\end{align*}
Therefore, every $f \in \ker(L_{r,\eps}) \cap K$ satisfies $\|P_Vf\|_H \leq r$.
Combined with $\|f\|_H \leq \|P_Vf\|_H + \eps$ from the beginning,
\begin{align*}
    d^m(K,H) \;\leq\; r + \eps.
\end{align*}

Finally, we see that $r>0$ should be fixed first and then $\eps>0$ chosen sufficiently small to make
$
    \frac{r+\eps}{r} \hspace{0.3mm} w^H\!(K \cap rB_H)
<
    a_m \hspace{0.3mm} r
$.
As $\eps \searrow 0$ with $r$ fixed, we get $d^m(K,H) \leq r$.
Then, as $r \searrow r_m^H\hspace{-0.3mm}(K)$, we get the result.
\end{proof}

Of course, Theorem \ref{General Result on the Gelfand Width} is only useful if we show how to estimate the Gordon width.
A simple sufficient condition uses the dyadic entropy numbers.

\begin{mydefine}{Dyadic Entropy Numbers of a Set}
    Given a subset $A$ of a normed space $(X,\|\cdot\|_X)$, define
\begin{align*}
    \eps_m(A,X)
\;\coloneqq\;
    \inf\!\big\{
        \eps>0
    \;:\:
        \textup{$A$ can be covered by $2^m$ closed $X$-balls of radius $\eps$ with centers lying in $A$}
    \big\}.
\end{align*}
\end{mydefine}

Recall Carl's inequality, which states that, for a bounded operator $T : X \to Y$ between Banach spaces,
$
    c_m(T) \lesssim m^{-\alpha}
$
for all $m$ implies
$
    \eps_m(T(B_X),Y) \lesssim m^{-\alpha}
$
for all $m$.
Our approach to estimating $r_m^H\hspace{-0.3mm}(K)$ is to observe that, for $\alpha > \frac{1}{2}$ and bounded, star-shaped $K$, conversely
$
    \eps_m(K,X) \lesssim m^{-\alpha}
$
for all $m$ implies
$
    d^m(K,H) \leq r_m^H\hspace{-0.3mm}(K) \lesssim m^{-\alpha}
$
for all $m$.

\begin{mycorollary}
\label{Converse to Carl's Inequality}
\textbf{The Reverse of Carl's Inequality}
\\
Let $K \subset H$ be bounded and satisfy the ``star-shaped'' property that $tK \subset K$ for all $t \in [0,1]$.
For $C>0$ and $\alpha > \frac{1}{2}$,
\begin{align*}
    \eps_m(K,H) \,\leq\, \frac{C}{m^\alpha}
    \quad\forall m \in \NN
\hspace{8mm}
\implies
\hspace{8mm}
    d^m(K,H)
\;\leq\;
    r_m^H\hspace{-0.3mm}(K)
\;\leq\;
    \frac{4C}{m^\alpha} \!\tup{
        \frac{32\alpha}{2\alpha-1}
    }^{\!2\alpha}\!\!
    \quad\;\;\forall \hspace{0.1mm} m \geq \!\tup{
        \frac{32\alpha}{2\alpha-1}
    }^{\!2}\!.
\end{align*}
\end{mycorollary}

\begin{proof}
\ref{Converse to Carl's Inequality}
\quad
Let $\caln(A,\|\cdot\|_H,\eps)$ denote the fewest number of balls of radius $\eps$ with centers in $A$ that can cover any given set $A \subset H$.
A rate on the dyadic entropy numbers naturally implies one on $\caln(K,\|\cdot\|_H,\eps)$ of the form 
$
    \eps_m(K,H)
\lesssim
    m^{-\alpha}
    \;\forall m
\implies
    \ln\!\big( \caln(K,\|\cdot\|_H,\eps) \big)
\lesssim
    \eps^{-1/\alpha}
    \;\forall \eps
$.
\footnote{
We need the assumption for \textit{all} $m$, because a bound on one particular entropy number does not imply a bound on $\ln( \caln(K,\|\cdot\|_H,\eps) )$ for \textit{all} $\eps$ as needed to estimate the Dudley integral. 
}
Specifically, under our assumption
$
    \eps_m(K,H)
\leq
    Cm^{-\alpha}
$,
one can readily show that, for all $\eps \leq 2C$, we have
\begin{align}
    \ln\!\big(
        \caln\big( K, \|\cdot\|_H, \eps\big)
    \big)
\;\leqspace\;
    2(2C/\eps)^{1/\alpha}.
    \label{the above}
\end{align}

Fix $m\in\NN$, $r \leq 4C$, and a contraction $P : H\to\ell^2(\RR^k)$.
For any $f,g \in K \cap rB_H$, we have
$
    \|P(f)-P(g)\|_{\ell^2(\RR^k)}
\leq
    \|f-g\|_H
\leq
    2r
$,
i.e., $P(K \cap rB_H)$ has diameter at most $2r$.
Thus, using Dudley's inequality (see, e.g., Theorem 8.23 in~\cite{Holger_Simon}),
using the fact that $A \subset B \implies \caln(A,\|\cdot\|_H,\eps) \leq \caln(B,\|\cdot\|_H,\eps/2)$,
and some other simplifications, we obtain
\begin{align*}
    w\big(
        P(K \cap rB_H)
    \big)\!
&\;\leqspace\;
    4\sqrt{2} \int_0^r \sqrt{\ln\!\big(
        \caln\big( P(K \cap rB_H), \|\cdot\|_{\RR^k}, \eps\big)
    \big)} \dee \eps
    &\plaintext{(Dudley's inequality)}
\\
&\;\leqspace\;
    4\sqrt{2} \int_0^r \sqrt{\ln\!\big(
        \caln\big( K, \|\cdot\|_H, \eps/2 \big)
    \big)} \dee \eps
    &\plaintext{(since $P$ contracts)}
\\
&\;\leqspace\;
    8 \int_0^r (4C/\eps)^{1/(2\alpha)} \dee \eps
    &\plaintext{(by \eqref{the above}, if $r \leq 4C$)}
\\
&\;\equalspace\;
    g(\alpha,C) \, r^{1-1/(2\alpha)}
    &\plaintext{(since $\alpha>1/2$)}
\vphantom{
    8 \int_0^r (2C/\eps)^{1/(2\alpha)} \dee \eps
}
\end{align*}
where
$
    g(\alpha,C)
\coloneqq
    \frac{16\alpha}{2\alpha-1}(4C)^{1/(2\alpha)}
$.
Unfixing $P$ and $r$, we obtain
$
    w^H\!( K \cap rB_H )
\leq
    g(\alpha,C) \, r^{1-1/(2\alpha)}
$
for all $r \leq 4C$.

From the definition of $r_m^H\hspace{0.3mm}(K)$, recall that the expected norm $a_m$ of a Gaussian vector satisfies $\sqrt{m}/2 < a_m$.
Hence, if any $r \leq 4C$ satisfies the inequality
\begin{align}
    g(\alpha,C) \, r^{1-1/(2\alpha)}
\;\leq\;
    \frac{\sqrt{m}}{2} \, r
    \label{sufficient inequality}
\end{align}
then, by definition of $r_m^H\hspace{0.3mm}(K)$, we get
$
    r_m^H\hspace{-0.3mm}(K) \leq r
$.
We can easily solve \eqref{sufficient inequality} for
\begin{align*}
    r
\;=\;
    \!\tup{
        \frac{2}{\sqrt m} g(\alpha,C)
    }^{\!2\alpha}\!
\;\equalspace\;
    \frac{4C}{m^\alpha} \!\tup{
        \frac{32\alpha}{2\alpha-1}
    }^{\!2\alpha}\!,
\end{align*}
though this only satisfies the requirement $r \leq 4C$ if
$
    m
\geq
    \big( 32\alpha/(2\alpha-1) \big)^2
$.
For $m$ as large as that, we thus obtain
\begin{align}
    r_m^H\hspace{-0.3mm}(K)
\;\leq\;
    \frac{4C}{m^\alpha} \!\tup{
        \frac{32\alpha}{2\alpha-1}
    }^{\!2\alpha}\!.
    \label{hidden estimate}
\end{align}
Finally, by Theorem \ref{General Result on the Gelfand Width}, this implies the stated bound on the Gelfand widths.
\end{proof}

\section{The Gelfand Width of the ReLU Atomic Norm Ball}

Now, we will apply Corollary \ref{Converse to Carl's Inequality} to estimate the Gelfand widths of interest.
By equation (3.51) in \cite{Jonathan},
\begin{align*}
    \eps_m\big( B_\ReLU, H_d \big)
\;\leq\;
\frac{A_d}{m^{1/2 + 3/(2d)}}
\end{align*}
for all $m$, where $H_d$ is the $L^2$ space appearing in the definition of the ReLU dictionary
and $A_d > 0$ is a constant depending on $d$.
\footnote{
There is a difference in convention.
The source does \textit{not} constrain the centers of the balls whereas we constrain them to lie in the set which we are covering.
However, their definition $\Tilde{\eps}_m$ and ours $\eps_m$ are related by $\Tilde{\eps}_m \leq \eps_m \leq 2\Tilde{\eps}_m$ and the factor $2$ can be absorbed into~$A_d$.
}
By Corollary \ref{Converse to Carl's Inequality}, we thus have
\begin{align*}
    d^m\big( B_\ReLU, H_d \big)
\;\leq\;
    \frac{C_d}{m^{1/2 + 3/(2d)}}
\end{align*}
for all $m$ (absorbing the first finitely many values of $m$---not covered by the corollary---into the constant).
This gives~\eqref{new upper bound}.

Let us discuss something that has been questioned about the result $d^m(B_\ReLU,H_d) \asymp_d m^{-(1/2 + 3/(2d))}$ which we just proved.
The exponent in $m^{-(1/2 + 3/(2d))}$ happens to match the optimal exponent in the \textit{approximation rate} of width~$m$ ReLU networks
(see Theorem 3 and Corollary 2 in \cite{Jonathan}).
To be clear, for a general dictionary with corresponding atomic norm ball $B_\ast$, we can define the $m$-term \textit{approximation rate} as
\begin{align*}
    E_m(\cald,H)
\;\coloneqq\;
    \sup_{f \in B_\ast} \inf_{f_m \in \Sigma_m} \|f-f_m\|_H
\hspace{1cm}
\mathrm{where}
\hspace{1cm}
    \Sigma_m
\;\coloneqq\;
    \!\set{
        \sum_{j=1}^m c_j \varphi_j
    \;:\;
        (\sample{\varphi}{m}) \in \cald^m
    \;:\;
        \sum_{j=1}^m |c_j| \leq 1
    }\!.
\end{align*}
Interpreting $E_m(\cald,H)$ as how well one can do with a fixed model class and complete information about $f$,
while interpreting $d^m(B_\ast,H)$ as how well one can do to algorithmically recover a function $f$ under \textit{incomplete} information,
it is surprising that the two would agree.
In fact, corroborating these interpretations, one can prove that $E_m(\cald,H) \leq 2 \hspace{0.3mm} d^m(B_\ast,H)$.
Remarkably, our method of proof actually \textit{implies} that the two decay with the same exponent,
provided this exponent is faster than $m^{-1/2}$ and the dictionary has polynomial covering numbers.
Indeed, under mild assumptions on the dictionary, Theorem 10 in~\cite{Jonathan} states that, \textit{if}
$
    E_m(\cald,H) \lesssim m^{-\alpha}
$
for all $m$,
then the dyadic entropy numbers $\eps_m(B_\ast,H)$ satisfy
$
    \eps_{m\ln(m)}(B_\ast,H) \lesssim m^{-\alpha}
$
for all $m$.
For $\alpha > 1/2$, an argument similar to the proof of Corollary \ref{Converse to Carl's Inequality} then yields
$
    d^m(B_\ast,H) \lesssim m^{-\alpha}
$
up to logarithmic terms.

\section{Conclusion}

Prior to this note,
$
    d^m(B_\ReLU,H_d)
\leq
    \min\!\big\{ m^{-1/4 - 3/(8d+12)} \mathrm{polylog}_d(m) ,\, A_dm^{-3/2d} \big\}\!
$
and 
$
    d^m(B_\ReLU,H_d) \geq c_d \, m^{-(1/2 + 3/2d)}
$
were the best known bounds on the Gelfand width from the title of this note.
By proving \eqref{all the widths} and then applying the results of~\cite{Jonathan} to estimate $r_m^H\hspace{-0.3mm}(K)$,
we have obtained the optimal upper bound $d^m(B_\ReLU,H_d) \leq C_d \, m^{-(1/2 + 3/2d)}$.

\section{Acknowledgments}

I would like to thank Shahar Mendelson for introducing me to the concept of the Gordon width,
Grigoris Paouris for referring me to some of the early literature on Gelfand widths and numbers,
Jonathan Siegel for general encouragement and suggesting the truncation used in the proof of Theorem \ref{General Result on the Gelfand Width} which replaces a previously over-complicated argument,
Rahul Parhi for general encouragement and pointing out the relevance of the star-shaped case,
and Simon Foucart for general feedback on the presentation of this note.

\section{Declaration of Generative AI Use}

During the preparation of this work, the author used consumer grade GPT-6 astra from the lowest paid subscription tier in early fall of 2026.
There are three flavors of AI usage in this project.

First, AI was used to accelerate many processes which would merely have taken longer otherwise,
including proof reading but, emphatically, also mathematical computations.
For example, the technical qualifications included as footnotes in the discussion of the existing literature were AI generated (although the author has edited them).

Second, AI was used to refine features which otherwise would have been left in a rougher state.
For instance, it was used to make the constant in Theorem \ref{General Result on the Gelfand Width} and Corollary \ref{Converse to Carl's Inequality} explicit.
Also, Lemma \ref{WLOG Assumption} originated from AI; the author had originally planned to simply assume that the Kolmogorov widths tend to zero (which is readily verified for the application at hand), 
but the AI tool pointed out that this could essentially be assumed for free without loss of generality via an argument that the author edited to create Lemma \ref{WLOG Assumption}.

Third, after already developing most of this note (with the AI assistance),
the AI tool was prompted out of morbid curiosity to just solve the original problem of estimating $d^m(B_\ReLU,H_d)$.
After some back and forth, the AI tool uncovered (a) that Theorem \ref{General Result on the Gelfand Width} could be obtained by going through the Gelfand numbers of the identity operator
and (b) that enough of Corollary \ref{Converse to Carl's Inequality} to estimate $d^m(B_\ReLU,H_d)$ could be obtained by applying equation (19) in \cite{alternative}.
After being made aware of these alternative approaches, a mention to both was added to the ``literature'' section.

In summary, AI has accelerated and polished this work, but the major ideas in this note are original.
Even the literature review was primarily done the old-fashioned way (see the ``acknowledgments'' section).
Any AI-generated ideas have been thoroughly rewritten in the author's own words, for which the author assumes full responsibility.

\end{document}

Gaussian Measurements Multivar Draft 6 (TEMPLATE)

We show that the Gelfand width from the title satisfies
$
    d^m
\lesssim_d
    m^{-\tup{\frac 12 + \frac{3}{2d}}}
$.
    The previous upper bound was
$
    d^m \lesssim_d \min\!\set{
        m^{ -\tup{\frac 14 + \frac{3}{8d+12}} } \mathrm{polylog}_d(m)
    }\!
$
    and the lower bound was
$
    d^m
\gtrsim_d
    m^{-\tup{\frac 12 + \frac{3}{2d}}}
$.
    This answers a significant open question in the approximation theory of neural networks.